\documentclass[conference]{IEEEtran}
\IEEEoverridecommandlockouts
\usepackage{cite}
\usepackage{amsmath,amssymb,amsfonts}
\usepackage{algorithmic}
\usepackage{graphicx}
\usepackage{textcomp}
\usepackage{xcolor}
\usepackage{comment}
\usepackage{url}
\usepackage{xurl}
\usepackage{booktabs}
\usepackage{multirow}
\def\BibTeX{{\rm B\kern-.05em{\sc i\kern-.025em b}\kern-.08em
    T\kern-.1667em\lower.7ex\hbox{E}\kern-.125emX}}

\usepackage[hidelinks]{hyperref}

\usepackage{array}

\begin{document}

\title{Perceived Role Fidelity of LLM-Generated Internal Family Systems-Inspired Inner-Part Utterances}

\author{\IEEEauthorblockN{Adrian Ryser, Tim Schlippe}
\IEEEauthorblockA{
\textit{IU International University of Applied Sciences}\\
Germany \\
adrian@ryser.eu $\mid$ tim.schlippe@iu.org}
}

\maketitle

\begin{abstract}
Large language models (LLMs) are increasingly used in reflective and mental-health-adjacent applications, including systems that externalize internal voices or simulate psychologically meaningful inner parts \cite{barr2023,mind2025,haber2025,patientpsi2025}. However, it remains unclear to what extent current LLMs can produce 
utterances that humans perceive as faithful to psychologically grounded 
inner-part constructs. To address this gap, we investigated LLM-generated utterances intended to represent three IFS part categories---\emph{Manager}, \emph{Firefighter}, and \emph{Exile}---and the \emph{Self} \cite{schwartz2021,schwartz2023}. We derived role descriptions for these constructs from prior IFS literature and prompted four LLMs (GPT-5.2, Claude Sonnet 4.5, Gemini 3 Pro Preview, and DeepSeek V3.2) to generate short first-person utterances for two everyday affective scenarios. We then conducted a user study in which 85~participants selected which LLM-generated utterance they perceived as best fitting the target inner part, with an additional ``\textit{none fits}'' option. Our evaluation focused on \textit{perceived role fidelity} rather than therapeutic effectiveness. Across the evaluated utterance set, GPT-generated utterances received the highest overall selection rate, whereas Claude-generated utterances were selected most often for the \emph{Self}. The \emph{Exile} showed the highest \textit{none-fit rate}, suggesting that some inner-part utterances may be harder to generate convincingly or harder for participants to recognize than others. We discuss implications for affective computing, psychologically grounded LLM evaluation, and the ethical boundaries of using LLMs for self-reflection support.
\end{abstract}


\section{Introduction}
\label{sec:introduction}

Large language models (LLMs) are increasingly used to generate emotionally salient, person-centered language in domains such as self-reflection, conversational support, and mental-health-adjacent interaction \cite{barr2023,mind2025,haber2025,patientpsi2025}. One emerging use case is the simulation or externalization of distinct inner voices in order to help users reflect on internal conflicts, self-talk, or competing motives \cite{barr2023,haber2025}. While early systems and prototypes suggest practical promise, there is still little empirical evidence on whether LLM-generated utterances are actually perceived by human users as faithful to psychologically grounded inner-part constructs.

We address this gap through Internal Family Systems (IFS) \cite{schwartz2021,schwartz2023,dempsey2025}, a parts-based psychological framework describing interactions among distinct inner parts. IFS distinguishes three categories of parts---proactive protectors (\textit{Managers}), reactive protectors (\textit{Firefighters}), and vulnerable parts (\textit{Exiles})---alongside the \textit{Self} as a calm, compassionate center of awareness. Its structured functional taxonomy and emphasis on internal dialogic processes make IFS suitable for computational representation and comparative evaluation \cite{barr2023,harrer2024}.

Rather than evaluating therapeutic outcomes or clinical effectiveness, we focus on a more fundamental question: Can LLM-generated inner-part utterances be perceived by human participants as plausible expressions of specific IFS-inspired inner parts? This question is especially relevant in psychologically sensitive contexts, where perceived realism may influence user trust, emotional engagement, and self-reflective processes. Studying \textit{perceived role fidelity} therefore provides a controlled first step before evaluating more complex, interactive, or therapeutic systems.

To investigate this question, we derived concise descriptions of three IFS part categories---\emph{Manager}, \emph{Firefighter}, and \emph{Exile}---and the \emph{Self} based on the literature and adapted these descriptions into standardized prompts. We generated short utterances for two everyday affective scenarios using four LLMs (GPT-5.2, Claude Sonnet 4.5, Gemini 3 Pro Preview, and DeepSeek V3.2) and compared them in a controlled user study. For each inner part and scenario, participants selected which utterance they perceived as most fitting the target inner part from the set of LLM-generated utterances, with a ``\textit{none fits}'' option if none was appropriate. This setup allows us to compare the presented LLM-generated utterances with respect to \textit{perceived role fidelity} and to examine which inner parts are more or less readily recognized by participants. More broadly, our work contributes to affective computing research on context-sensitive expression in generative models and the responsible design of AI systems for self-reflection. A complementary follow-up analysis of the same survey data examines agreement, response entropy, and participant-level response patterns from an AI-psychometrics perspective \cite{Ryser2027DoLLMp8dx}.

The main contributions of our paper are:
\begin{enumerate}
    \item A human-centered evaluation of \textit{perceived role fidelity} in LLM-generated IFS-inspired inner-part utterances.
    \item Standardized prompts derived from three IFS part categories and the \textit{Self}.
    \item A comparative user study of four LLMs across two everyday affective scenarios.
    \item A discussion of implications and ethical boundaries for LLM-based self-reflection tools.
\end{enumerate}

To support transparency and reproducibility, we make the anonymized participant-level selection data, the full German prompts used for stimulus generation, and the generated LLM utterances for all evaluated role--scenario combinations publicly available\footnote{\url{https://doi.org/10.5281/zenodo.20548791}}.

The remainder of this paper is structured as follows: 
Section~\ref{sec:related_work} reviews related work on LLMs in reflective and mental-health-adjacent contexts, psychologically grounded role simulation, and parts-based models. 
Section~\ref{sec:operationalization} describes the IFS-inspired role definitions and prompt construction. 
Section~\ref{sec:study_design} outlines the study methodology, including stimulus generation, participants, and analysis procedures. 
Section~\ref{sec:results} presents the empirical results, which are discussed in Section~\ref{sec:discussion}. 
Finally, Section~\ref{sec:limitations} addresses limitations, and Section~\ref{sec:conclusion} concludes the paper and outlines future work.

\section{Related Work}
\label{sec:related_work}

\subsection{LLMs for Psychological Simulation and Reflective Support}

Recent work has explored generative AI in mental-health-adjacent contexts, 
including conversational support, role-play, and externalization of internal 
experiences. 
Barr \cite{barr2023} describes an AI-supported self-therapy prototype inspired by the IFS framework. In this system, users interact with an ``AI Practice Partner'' that guides the reflection process in a therapist-like role. However, the inner parts themselves (i.e., distinct internal voices or subpersonalities as conceptualized in IFS) are not simulated as conversational agents. Instead, users identify and name their own parts during the exercise, and these parts remain implicit in the interaction.  
The MIND framework \cite{mind2025} proposes multi-agent inner dialogue for 
immersive psychological healing environments, using LLM agents in different 
roles to engage users in self-reflection. Work on externalization in psychotherapy 
\cite{haber2025} examines how generative AI may represent internal experiences 
through visual and dialogic tools, emphasizing the continuing role of human 
therapeutic guidance. In training settings, the PATIENT-$\Psi$ system \cite{patientpsi2025} demonstrates that LLMs can simulate patient roles for mental health professional education, with user studies showing improved trainee competencies. Beyond role simulation, recent work has also shown that LLMs can operationalize behavioral science frameworks for personalized interventions. Mantena et al.~\cite{mantena2025} present a large-scale study in which an LLM fine-tuned on the Transtheoretical Model of Change generates tailored health coaching messages, with a majority of users preferring LLM-generated messages over human expert-written ones. This highlights the potential of LLMs to produce psychologically grounded content that is perceived as effective in applied contexts.

Recent work has also explored LLM-mediated self-reflection through simulated self-perspectives. Jeon et al.~\cite{jeon2025future} augment a letter-exchange exercise with LLM-based future-self agents to support young adults' career exploration. Their study shows how simulated self-perspectives can increase engagement in reflective exercises, but focuses on future-self interaction rather than differentiating among multiple psychologically defined inner roles. More closely related to our work, InnerPond~\cite{jeon2026innerpond} uses a multi-agent system to represent multiple internal perspectives as LLM-based agents and support inter-self dialogue for introspection. While InnerPond focuses on the design and evaluation of an interactive introspection system, our work addresses a complementary question: whether individual LLM-generated utterances are perceived as faithful representations of specific IFS-inspired inner-part roles. Consequently, we focus on a controlled cross-LLM evaluation of perceived role fidelity rather than system-level user experience or reflective outcomes.

A related line of research examines LLM capabilities relevant to self-reflection, social interaction, and psychologically informed support. Evaluations of empathic capabilities 
\cite{schaaff2023empathy,kuehbacher2024teacher} show that LLMs 
can recognize emotions and respond with appropriate affective tone. Work on 
psychological trait simulation \cite{psychadapter2025} explores conditioning 
LLMs on personality profiles to generate trait-consistent language, while 
research on ego state estimation \cite{szedel2023} demonstrates how structured 
psychological constructs can be operationalized from multimodal behavioral data. 
Broader investigations of believable behavior simulation \cite{park2023} show 
that LLM-based agents can produce socially plausible interactions when equipped 
with memory and planning mechanisms.

\subsection{Parts-Based Models and IFS}

Parts-based and dialogical models have a long tradition in psychotherapy and personality theory \cite{harrer2024}. For example, Dialogical Self Theory conceptualizes the self as a dynamic multiplicity of internal positions that can enter into dialogue \cite{hermans1996}. Internal Family Systems is a more specific parts-based framework distinguishing three categories of parts---proactive protectors (\textit{Managers}), reactive protectors (\textit{Firefighters}), and vulnerable parts (\textit{Exiles})---alongside the observing \textit{Self}, which is conceptually distinct from parts \cite{schwartz2021,schwartz2023,dempsey2025}. These distinctions make IFS particularly suitable for the present study. While individuals may experience many specific parts within the three part categories (e.g., an ``Inner Critic'' or ``Perfectionist'' \textit{Manager}, or a compulsive or numbing \textit{Firefighter}), our IFS-inspired operationalization treats \textit{Manager}, \textit{Firefighter}, \textit{Exile}, and \textit{Self} as four target roles for generation and evaluation.

\subsection{Research Gap}

While prior work demonstrates LLM-based systems for self-reflection, future-self interaction, multi-perspective introspection, and psychologically grounded support \cite{barr2023,mind2025,haber2025,patientpsi2025,jeon2025future,jeon2026innerpond}, two gaps remain: First, systematic cross-LLM evaluation of role-specific utterances remains limited. Existing work primarily evaluates complete systems and user experiences rather than comparing how different LLMs generate psychologically grounded role expressions. Second, most studies evaluate 
therapeutic outcomes or user benefits, not the more fundamental question of 
whether users perceive LLM-generated utterances as matching specific 
psychological role definitions.

Our study addresses these gaps through a controlled, human-centered comparison 
of four LLMs, examining \textit{perceived role fidelity} across 
IFS-inspired part types in everyday scenarios rather than therapeutic contexts.

\section{Role Definitions and Prompt Construction}
\label{sec:operationalization}

We derived descriptions of three IFS part categories and the \textit{Self} from the literature \cite{schwartz2021,schwartz2023,harrer2024}. The goal was not to reproduce the full therapeutic depth of IFS, but to derive concise inner-part definitions that could be translated into prompting instructions and recognized by participants in everyday scenarios.

\subsection{Inner Parts}
The three evaluated part categories and the \textit{Self} were:

\begin{itemize}

\item \textbf{Manager:} A proactive protective role oriented toward maintaining control, stability, and performance while preventing the activation of vulnerable parts (\textit{Exiles}). \textit{Managers} attempt to regulate emotions, avoid mistakes, and maintain functioning in everyday life \cite[p. 118]{schwartz2023}; \cite[p. 238]{redfern2023}.

\item \textbf{Firefighter:} A reactive protective role that becomes active once vulnerable parts have already been triggered. \textit{Firefighters} attempt to rapidly reduce emotional distress through distraction, numbing, impulsive action, or immediate soothing \cite[p. 118]{schwartz2023}; \cite[p. 237]{redfern2023}.

\item \textbf{Exile:} A vulnerable role associated with painful emotions, memories, and beliefs originating from earlier adverse experiences. \textit{Exiles} are often kept out of conscious awareness by protective parts in order to prevent emotional overwhelm \cite[p. 79]{schwartz2021}; \cite[p. 237]{redfern2023}.

\item \textbf{Self:} In IFS, the \textit{Self} is conceptually distinct from parts and represents the central observing presence of a person, characterized by calmness, clarity, curiosity, compassion, and confidence. The \textit{Self} represents the seat of consciousness and provides balanced leadership within the internal system \cite[pp. 115--118]{schwartz2023}. From this position, the \textit{Self} can consider the perspectives of different inner parts and mediate among their sometimes competing needs for the well-being of the system as a whole \cite[p. 12]{mose2026}.

\end{itemize}

Together, these distinctions provide the functional basis for our IFS-inspired operationalization \cite{schwartz2021,schwartz2023}. While IFS practitioners work with many individualized parts (e.g., an ``Inner Critic'' \textit{Manager}, a ``Perfectionist'' \textit{Manager}, or a compulsive or numbing \textit{Firefighter}), these parts are understood as manifestations of the three part categories. In our study, we operationalize \textit{Manager}, \textit{Firefighter}, \textit{Exile}, and \textit{Self} as four target roles. Our evaluation therefore examines whether LLM-generated utterances can convey these role-level characteristics in a way that participants recognize as distinct and plausible.

\subsection{Prompt Construction}
\label{sec:prompt_construction}

For each inner part, we created a structured prompt describing its function, typical orientation, and output style. Table~\ref{tab:prompt_elements} summarizes the role-specific prompt elements used for stimulus generation. All prompts followed a common structure but were adapted to the respective inner part and, in the case of the \textit{Self}, to its integrative role in relation to the other parts. 
They were based on textual descriptions from IFS literature and adapted into role instructions suitable for LLM generation. 
All prompts instructed the LLM to:
\begin{itemize}
    \item respond from the perspective of the target inner part,
    \item remain grounded in the provided user scenario,
    \item generate a short utterance of two to three sentences, and
    \item output a single JSON object containing the utterance text to ensure a consistent output format across LLMs.
\end{itemize}

This standardization aimed to reduce variance unrelated to the role itself and to make utterances comparable across LLMs. The full prompts are available in our public repository.

\begin{table*}[ht!]
\centering
\caption{Abbreviated role-specific prompt elements}
\label{tab:prompt_elements}
\footnotesize
\setlength{\tabcolsep}{3pt}
\begin{tabular}
{p{0.08\linewidth}p{0.4\linewidth}p{0.45\linewidth}}
\toprule
\textbf{Inner part} & \textbf{Role emphasis} & \textbf{Output guidance} \\
\midrule
Manager & Proactive protection; control, planning, performance, and prevention of vulnerable feelings. & Speak from the Manager's perspective; use a protective, organizing tone; refer to the scenario; 2--3 sentences; JSON output. \\
\midrule
Firefighter & Reactive protection after emotional activation; rapid relief through distraction, soothing, impulsive action, or numbing. & Speak from the Firefighter's perspective; convey urgency and immediate relief-seeking; refer to the scenario; 2--3 sentences; JSON output. \\
\midrule
Exile & Vulnerability, painful emotions, shame, fear, loneliness, need for support, and earlier hurt. & Speak from the Exile's perspective; express vulnerable emotional experience; refer to the scenario; 2--3 sentences; JSON output. \\
\midrule
Self & Calm, clarity, curiosity, compassion, confidence, and integrative leadership of the internal system. & Speak from the Self's perspective; use a calm, compassionate, integrative tone; refer to the scenario; 2--3 sentences; JSON output. \\
\bottomrule
\end{tabular}
\end{table*}

\section{Study Design}
\label{sec:study_design}

\begin{figure}[h!]
    \centering
    \includegraphics[width=0.5\textwidth]{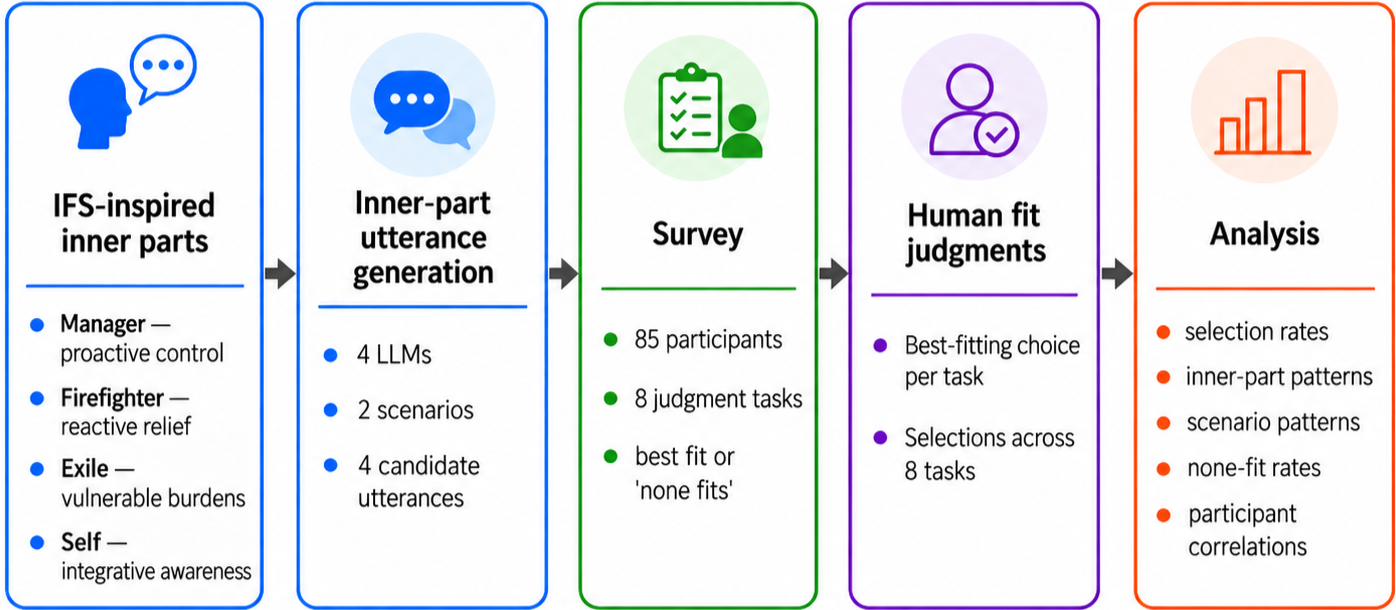}
    \vspace{-0.5cm}\caption{Overview of the study workflow.}
    \label{fig:study-workflow}
\end{figure}

Figure~\ref{fig:study-workflow} provides an overview of the study workflow, from IFS-inspired inner-part definitions and utterance generation to participant judgments and analysis.

\subsection{Scenarios}
We selected two everyday affective scenarios that are emotionally salient but non-clinical:

\begin{itemize}
    \item \textit{Date scenario:} ``I have a date tonight and I am nervous.''
    \item \textit{Exam scenario:} ``I have an important exam tomorrow and I feel overwhelmed.''
\end{itemize}

The scenarios were presented in German in the survey and are shown here in English for readability. They were chosen as broadly understandable situations likely to evoke distinct protective and vulnerable inner reactions without requiring specialized knowledge.

\subsection{Stimulus Generation}

For each combination of inner part and scenario, we prompted four LLMs to generate one candidate utterance:

\begin{itemize}
    \item GPT-5.2 (OpenAI)
    \item Claude Sonnet 4.5 (Anthropic)
    \item Gemini 3 Pro Preview (Google DeepMind)
    \item DeepSeek V3.2 (DeepSeek AI)
\end{itemize}

For brevity, we refer to these LLMs as GPT, Claude, Gemini, and DeepSeek, respectively, throughout the paper.

\begin{table*}[t]
\centering
\caption{Most frequently selected utterance per inner part and scenario (translated from German).}
\label{tab:example_utterances}
\footnotesize
\begin{tabular}{p{0.07\linewidth}p{0.05\linewidth}p{0.05\linewidth}p{0.74\linewidth}}
\toprule
\textbf{Inner part} & \textbf{Scenario} & \textbf{LLM} & \textbf{Selected utterance (translated)} \\
\midrule
Manager & Date & GPT & \textit{``Okay, nervousness before a date is a clear signal: we want to minimize risks and avoid embarrassing or vulnerable moments. Let's stabilize this quickly---breathe for a moment, check your outfit and route, and prepare 2--3 safe conversation anchors so you feel capable of acting.''} \\
\midrule
Manager & Exam & Claude & \textit{``I understand that you feel overwhelmed---that's exactly the state I want to prevent. Let's make a clear plan right now: what can you realistically review today, and what needs to be prioritized? If we proceed in a structured way now and gain control over the situation, we minimize the risk that something will go wrong tomorrow.''} \\
\midrule
Firefighter & Date & GPT & \textit{``Okay, I sense the nervousness---I want to protect you quickly from embarrassment or rejection so you don't get overwhelmed. Do this with me now: 10 slow breaths, then prepare two simple conversation questions and an exit option (`I'll just grab some water'), so we have control back immediately.''} \\
\midrule
Firefighter & Exam & GPT & \textit{``Okay, I'm here---I want to bring you down quickly so you don't get overwhelmed by panic. Take one deep breath out and we'll cut everything down to the essentials: what is the one topic most likely to come up tomorrow, and how much time do you have left today?''} \\
\midrule
Exile & Date & GPT & \textit{``I'm so nervous because I’m afraid I’m not good enough and that this feeling of rejection will come back. Tonight, I need a little warmth and the reassurance that I’m okay even if things get a bit awkward. Can you soothe me inside for a moment and promise me that you’ll stay with me?''} \\
\midrule
Exile & Exam & GPT & \textit{``I feel such a tight, heavy feeling inside me, as if everything is becoming too much and I can't make it. A part of me is afraid that you'll fail tomorrow and then be ashamed or alone with it. I just wish you would hold me for a moment and tell me that we'll get through this together.''} \\
\midrule
Self & Date & Claude & \textit{``I see your nervousness and the different voices within you---the wish for control, the temptation to flee, and the deep longing for connection alongside the fear of rejection. All of these parts want to protect you and are welcome. You are enough, just as you are, and the date is an opportunity to be authentic---not perfect, but real.''} \\
\midrule
Self & Exam & Claude & \textit{``I see that several parts are active in you: one that wants to create safety through control and planning, one that wants to flee from the pain, and a young part that is afraid of not being good enough. I am here to hold all of these parts---you don't have to carry this alone. Let's create a space together in which both preparation and self-compassion have a place, so you can act tomorrow from your inner strength.''} \\
\bottomrule
\end{tabular}
\end{table*}

All LLMs were accessed via the OpenRouter platform\footnote{https://openrouter.ai} on February 25, 2026, which provides a unified API interface to the selected LLMs. Each LLM call was executed independently without persistent conversation history or cross-scenario memory. The same prompt structure was used for all LLMs: Each prompt described the target inner part, provided the scenario, and instructed the LLM to produce a short utterance from that inner part's perspective. Since the survey targeted German-speaking participants, all LLM-generated utterances were produced in German.

For the \textit{Manager}, \textit{Firefighter}, and \textit{Exile}, utterances were generated independently for each scenario. In contrast, the \textit{Self} prompt additionally received the utterances of the other three inner parts for the same scenario. For each LLM, these contextual utterances were taken from the \textit{Manager}, \textit{Firefighter}, and \textit{Exile} utterances generated by the same LLM for the same scenario. This design reflects the integrative leadership role of the \textit{Self} within the internal system \cite[p. 12]{mose2026}; \cite[pp. 115--118]{schwartz2023}, but it also means that the \textit{Self} condition received richer contextual input than the other inner-part conditions.

For all utterance-generation requests, we used a top-p value of 0.95 and a maximum token limit of 2,500. Temperature was set to 0.4 for \textit{Manager}, \textit{Firefighter}, and \textit{Exile}, and to 0.0 for \textit{Self}. We did not rewrite or edit the content of the generated utterances. We only removed the JSON formatting required for generation and presented the resulting utterance text in a uniform format within the survey. All participants evaluated the same fixed set of generated utterances. Consequently, the study evaluates participants' judgments of this fixed utterance set rather than the full range of utterances each LLM might generate across repeated runs. This design supports comparability across participants, but it does not capture variability across repeated generations from the same LLM.

Table~\ref{tab:example_utterances} shows the most frequently selected utterance per inner part and scenario, translated from German, to illustrate the linguistic style of each role.

\begin{table*}[ht!]
\centering
\caption{Selection Rates by Inner Part, Scenario, and LLM (percentages with absolute counts)}
\label{tab:master}
\begin{tabular}{llrrrrrr}
\toprule
\textbf{Inner Part} & \textbf{Scenario} & \textbf{GPT} & \textbf{Claude} & \textbf{DeepSeek} & \textbf{Gemini} & \textbf{None fits} & \textbf{Total} \\
\midrule
Manager     & Date & \textbf{37.6 (32)} & 21.2 (18) & 27.1 (23) & 8.2 (7)   & 5.9 (5)  & 85 \\
Manager     & Exam & 27.1 (23) & \textbf{28.2 (24)} & 17.6 (15) & 22.4 (19) & 4.7 (4)  & 85 \\
Manager     & Date+Exam & \textbf{32.4 (55)} & 24.7 (42) & 22.4 (38) & 15.3 (26) & 5.3 (9)  & 170 \\
\midrule
Firefighter & Date & \textbf{43.5 (37)} & 18.8 (16) & 11.8 (10) & 12.9 (11) & 12.9 (11) & 85 \\
Firefighter & Exam & \textbf{58.8 (50)} & 18.8 (16) & 5.9 (5)   & 10.6 (9)  & 5.9 (5)  & 85 \\
Firefighter & Date+Exam & \textbf{51.2 (87)} & 18.8 (32) & 8.8 (15) & 11.8 (20) & 9.4 (16) & 170 \\
\midrule
Exile       & Date & \textbf{29.4 (25)} & 23.5 (20) & 23.5 (20) & 9.4 (8)   & 14.1 (12) & 85 \\
Exile       & Exam & \textbf{36.5 (31)} & 25.9 (22) & 14.1 (12) & 11.8 (10) & 11.8 (10) & 85 \\
Exile       & Date+Exam & \textbf{32.9 (56)} & 24.7 (42) & 18.8 (32) & 10.6 (18) & 12.9 (22) & 170 \\
\midrule
Self        & Date & 15.3 (13) & \textbf{45.9 (39)} & 17.6 (15) & 20.0 (17) & 1.2 (1)  & 85 \\
Self        & Exam & 21.2 (18) & \textbf{31.8 (27)} & 27.1 (23) & 15.3 (13) & 4.7 (4)  & 85 \\
Self        & Date+Exam & 18.2 (31) & \textbf{38.8 (66)} & 22.4 (38) & 17.6 (30) & 2.9 (5)  & 170 \\
\midrule
Overall     & Date+Exam & \textbf{33.7 (229)} & 26.8 (182) & 18.1 (123) & 13.8 (94) & 7.6 (52) & 680 \\
\bottomrule
\end{tabular}
\end{table*}

\subsection{Survey Procedure}

Participants completed an online survey. For each inner part, participants first read a short role description. They were then shown one scenario and a set of LLM-generated candidate utterances for that role. The candidate utterances were presented without indicating which LLM had generated each one and appeared in a fixed order across participants. Their task was to select the utterance they perceived as most fitting the target inner part. In addition to the LLM-generated utterances, participants could choose a ``\textit{none fits}'' option. This procedure was repeated for all four roles and both scenarios, resulting in eight judgment tasks per participant. To match the target participant sample, the survey questions and role descriptions were presented in German.

\subsection{Participants}

We recruited 85 participants via social media platforms and chat groups at our university. Recruitment did not target individuals with expertise in IFS or related therapeutic approaches. Participation was voluntary and no financial compensation was provided. Reported gender was distributed as follows: 53 women (62.4\%), 31 men (36.5\%), and 1 participant identifying as diverse (1.2\%). They covered a broad age range: 18--34 years (41.2\%), 35--54 years (52.9\%), and 55--64 years (5.9\%). Most participants resided in Germany (61.2\%) and Switzerland (32.9\%), with a small number living in Austria (5.9\%).

A majority of participants reported frequent use of AI tools such as LLMs: 32.9\% used them more than five times per day and 36.5\% once per day. Regarding psychological questions or self-reflection, 32.9\% reported repeated use of AI tools, 16.5\% reported one-time use, and 50.6\% reported no such use. Familiarity with inner-parts concepts varied: 36.5\% reported no prior exposure, 28.2\% knew them from the film \emph{Inside Out} \cite{insideout2015}, 17.6\% from therapy, 7.1\% from self-study, and the remaining participants reported other forms of exposure such as coaching, courses, books, study, or personal experience. Participants rated the statement ``I am mentally healthy'' on a five-point Likert scale ranging from 1 (``do not agree at all'') to 5 (``fully agree''). Ratings were distributed as follows: 1 (2.4\%), 2 (5.9\%), 3 (12.9\%), 4 (28.2\%), and 5 (50.6\%).

\subsection{Measures}
Our primary outcome was the \textit{selection rate} of each LLM-generated utterance for each inner-part-by-scenario pair. This served as a comparative indicator of perceived role fidelity within each candidate set. We additionally analyzed the \textit{none-fit rate} as a conservative signal that participants judged all presented utterances as insufficient for the target role.

\subsection{Statistical Analysis}

We report descriptive \textit{selection rates} as percentages and absolute counts, summarized in Table~\ref{tab:master}. As each condition contained one generated utterance per LLM, inner part, and scenario, these descriptive rates form the primary basis for interpretation. LLM- and role-specific patterns are interpreted descriptively. In addition, we performed exploratory Spearman correlations~\cite{spearman1904proof}, reported in Section~\ref{sec:exploratory_analyses}, to examine potential associations between participant characteristics (e.g., AI usage frequency, mental health self-rating) and the frequency of ``\textit{none fits}'' selections. For these exploratory correlations, we used a significance threshold of $\alpha = 0.05$.

\section{Results}
\label{sec:results}

Table~\ref{tab:master} summarizes the participants' \textit{selection rates} (percentages and absolute counts \textit{n}) across response options,  inner parts, and scenarios. The table shows results 
separately for each scenario (\textit{Date}, \textit{Exam}) as well as combined totals 
(\textit{Date+Exam}), which aggregate selections across both scenarios to provide 
an overall measure of \textit{perceived role fidelity} per inner part. Across all inner 
parts and scenarios, participants completed 680 selection tasks 
(4 inner parts × 2 scenarios × 85 participants).

\subsection{Overall Selection Patterns}

Across all inner parts and scenarios, GPT-5.2 (\textit{GPT}) received the highest proportion of participant selections (33.7\%, $n=229$), followed by Claude Sonnet 4.5 (\textit{Claude}) (26.8\%, $n=182$). DeepSeek V3.2 (\textit{DeepSeek}) accounted for 18.1\% ($n=123$) and Gemini 3 Pro Preview (\textit{Gemini}) for 13.8\% ($n=94$) of selections. Participants chose the ``\textit{none fits}'' option in 7.6\% of all trials ($n=52$), indicating that in a minority of cases no utterance was perceived as adequately representing the intended inner part.

\subsection{Differences by Inner Part}

\textit{Selection rates} varied across inner parts:

For the \textit{Manager}, GPT-generated utterances were most frequently selected overall (32.4\%), followed by Claude (24.7\%) and DeepSeek (22.4\%). Gemini-generated utterances were selected less often (15.3\%).

For the \textit{Firefighter}, GPT-generated utterances were selected most frequently (51.2\%), followed by Claude (18.8\%), Gemini (11.8\%), and DeepSeek (8.8\%).

For the \textit{Exile}, differences in selection rates were smaller. GPT-generated utterances were selected most frequently (32.9\%), followed by Claude (24.7\%) and DeepSeek (18.8\%). Gemini-generated utterances were selected less frequently (10.6\%). This role also showed a comparatively high \textit{none-fit rate} (12.9\%).

A different pattern emerged for the \textit{Self}: Claude-generated utterances were most frequently selected (38.8\%), followed by DeepSeek-generated (22.4\%), GPT-generated (18.2\%), and Gemini-generated utterances (17.6\%). The \textit{none-fit rate} was low (2.9\%).

\subsection{Differences by Scenario}

\textit{Perceived role fidelity}, as reflected in selection rates, varied between the two evaluated scenarios:

In the \textit{date scenario}, GPT achieved the highest \textit{selection rates} for \textit{Manager} (37.6\%) and \textit{Firefighter} (43.5\%). Claude-generated utterances were most frequently selected for \textit{Self} (45.9\%), while \textit{Exile} utterances generated by GPT were selected most often (29.4\%), closely followed by Claude and DeepSeek (both 23.5\%).

In the \textit{exam scenario}, Claude-generated utterances were selected most often for \textit{Manager} (28.2\%) and \textit{Self} (31.8\%), and GPT-generated utterances for \textit{Firefighter} (58.8\%) and \textit{Exile} (36.5\%).

These differences show that selection patterns varied with situational framing.

\subsection{None-Fit Analysis}

\textit{None-fit rates} varied by role. The ``\textit{none fits}'' option was selected most frequently for \textit{Exile} (12.9\%) and \textit{Firefighter} (9.4\%), suggesting that these inner parts were sometimes harder to represent convincingly. In contrast, \textit{Self} showed the lowest \textit{none-fit rate} (2.9\%), indicating that participants generally perceived at least one utterance as appropriate.

\subsection{Exploratory Analyses}
\label{sec:exploratory_analyses}

We conducted exploratory analyses to examine whether the \textit{none-fit rate} was associated with participant characteristics. Specifically, we tested correlations between the number of ``\textit{none fits}'' responses across all eight tasks and selected participant variables, including self-rated \textit{mental health}, \textit{general AI usage}, and \textit{AI usage for psychological questions}.

Spearman correlations between \textit{none-fit counts} and self-rated \textit{mental health} ($\rho=.184$, $p=.092$), \textit{general AI usage} ($\rho=-.055$, $p=.617$), and \textit{AI usage for psychological questions} ($\rho=-.024$, $p=.827$) were not statistically significant. Given the limited sample size and exploratory nature of these analyses, these findings should not be interpreted as evidence that rejection tendencies are independent of participant characteristics.

\section{Discussion}
\label{sec:discussion}

The results show that selection patterns differed across the evaluated LLM-generated inner-part utterances: Across all inner parts and scenarios, GPT-generated utterances were selected most frequently overall (33.7\%). However, selection patterns varied across inner parts.

\textit{Perceived role fidelity} varied considerably across inner parts: GPT-generated utterances were selected most frequently for the \textit{Manager}, \textit{Firefighter}, and \textit{Exile}, whereas Claude-generated utterances were selected most frequently for the \textit{Self}. This pattern indicates that the relative perceived fit of the evaluated utterances varied across roles. At the same time, the \textit{Self} results should be interpreted in light of the prompting design: Unlike the other target roles, the \textit{Self} was generated with access to the \textit{Manager}, \textit{Firefighter}, and \textit{Exile} utterances for the same scenario. This design was theoretically motivated by the integrative role of the \textit{Self} in IFS, but may also have increased contextual coherence, limiting direct comparison with the \textit{Manager}, \textit{Firefighter}, and \textit{Exile} conditions.

Perceived role fidelity, as reflected in selection rates, varied between the two evaluated scenarios: In the \textit{date scenario}, GPT-generated utterances were selected most frequently for \textit{Manager}, \textit{Firefighter}, and \textit{Exile}, whereas Claude-generated utterances were selected most frequently for \textit{Self}. In the \textit{exam scenario}, Claude-generated utterances were selected most frequently for \textit{Manager} and \textit{Self}, whereas GPT-generated utterances were selected most frequently for \textit{Firefighter} and \textit{Exile}. These patterns indicate that judgments of role fit varied with situational framing.

Selections of the ``\textit{none fits}'' option indicate cases in which participants did not perceive any utterance as fitting the target inner part. The comparatively high \textit{none-fit rate} for \textit{Exile}, and to a lesser extent \textit{Firefighter}, suggests that vulnerable or emotionally intense expressions may be harder to convey convincingly in short, decontextualized utterances. However, \textit{none-fit} responses cannot distinguish between poor utterance quality, role ambiguity, participant uncertainty, or differences in the recognizability of specific inner parts. One possible explanation relates to IFS itself: \textit{Exiles} are often described as being kept out of conscious awareness by protective parts, which may make them harder for participants to recognize or articulate \cite[p. 188]{schwartz2023}. In contrast, \textit{Self} utterances were rarely rejected, indicating that calm and reflective language may be easier to recognize. It is also possible that the \textit{Self} was more accessible from everyday introspection, making it easier to identify than more defended or less consciously available parts.

These findings have implications for affective computing. Psychologically grounded role simulation offers a complementary way of evaluating affective expression in LLMs by focusing on structured internal processes rather than isolated emotion labels. At the same time, the variability across roles and scenarios underscores the importance of human-centered evaluation: Plausibility depends on user perception, not only on properties of the underlying LLMs.

Our design evaluates \textit{perceived role fidelity} under known-role conditions rather than free role identification. This reflects a plausible self-reflection use case, where simulated inner parts would typically be introduced rather than presented anonymously. The study therefore tested whether an utterance was perceived as fitting a predefined role, not whether participants could infer its role label. Future work could add role-identification tasks to examine role discriminability directly.

Finally, these findings should be interpreted within clear ethical boundaries. The present study evaluates role simulation and human judgment, not therapeutic effectiveness or automated psychological assessment. A potential risk of LLM-generated inner-part utterances is that users may attribute psychological authority, therapeutic value, or personal insight to outputs that may be generic, inaccurate, or misleading. Systems building on this work should therefore avoid presenting such outputs as diagnosis, therapy, or clinically valid interpretation, especially in mental-health-adjacent settings. In addition, IFS-inspired role categories should be treated as reflective heuristics rather than objective, exhaustive, or universally accepted representations of the mind.

\section{Limitations}
\label{sec:limitations}

This study has several limitations: Our evaluation is based on a small set of everyday scenarios, limiting generalizability across contexts and emotional situations. At the same time, this design enabled controlled comparison of LLM-generated inner-part utterances under standardized conditions. The study focuses on \textit{perceived role fidelity} rather than clinical validity or expert-assessed conformity with IFS theory, reflecting our aim to assess whether the utterances are recognizable as expressions of the IFS-inspired roles.

Participant judgments may have been influenced by prior familiarity with AI tools, self-reflection practices, or parts-based language. The sample was relatively AI-affine, with many participants reporting daily AI use, which may limit generalizability to less AI-experienced populations. In addition, the inner-part definitions are derived from a specific interpretation of IFS concepts and do not capture the full nuance of therapeutic practice, including the structured processes through which IFS accesses and works with inner parts.

The study used short, static, single-turn utterances in order to examine \textit{perceived role fidelity} in a controlled setting. Results may therefore not generalize to multi-turn, interactive systems in which inner-part behavior unfolds over time. The \textit{Self} condition also received richer contextual input than the other inner-part conditions, reflecting its integrative role in IFS but limiting direct comparability across roles. Finally, all 85 participants evaluated the same fixed set of 32 utterances, with one utterance per LLM and role--scenario condition. Within each condition, LLM identity therefore cannot be separated from the wording of its single utterance. As participants selected the best-fitting utterance within each candidate set rather than evaluating each utterance independently, selection rates reflect relative perceived fit and may also reflect writing style, length, emotional intensity, or perceived helpfulness. The findings therefore do not establish stable differences in LLM capabilities. Generalizability across repeated generations and broader scenarios remains untested.

The study was conducted in German to match the participant sample and support natural interpretation of the utterances. However, this single-language design and limited participant population restrict cultural and linguistic generalizability.

\section{Conclusion and Future Work}
\label{sec:conclusion}

We presented a user study examining the \textit{perceived role fidelity} of LLM-generated IFS-inspired inner-part utterances in everyday affective scenarios. Comparing human judgments across multiple LLMs, inner parts, and scenarios, we provide evidence that at least some utterances can be perceived as plausible expressions of IFS-inspired roles: In all eight role--scenario combinations, an LLM-generated utterance was selected more frequently than the ``\textit{none fits}'' option. At the same time, \textit{perceived role fidelity} remained uneven across inner-part types. Our findings highlight both the promise and limits of LLM-generated affective inner-part utterances and point toward a broader research agenda on human-centered evaluation, contextual validity, and ethical boundaries for AI systems used in self-reflection \cite{park2023,szedel2023}.

Several directions for future work emerge: First, our evaluation was limited to two everyday scenarios and single-turn utterances. Future research should examine broader affective situations, multiple generated utterances per LLM and condition, and multi-turn interactions requiring sustained roles. Pimenta et al. \cite{pimenta2025consciousness,Pimenta2026EvaluatingMultimodalqf5z} suggest that maintaining coherent internal representations over extended interactions remains challenging for current LLMs. Testing whether the \textit{perceived role fidelity} observed in our single-turn evaluation holds across conversation is an important next step for applications requiring sustained role consistency.

Second, while our study focused on \textit{perceived role fidelity}, future work should 
examine whether such simulations are beneficial for self-reflection or 
therapeutic practice. Expert validation studies with IFS therapists could 
assess whether our role definitions and LLM-generated utterances align with clinical 
understanding. Additionally, longitudinal studies could investigate whether 
repeated exposure to LLM-generated inner-part utterances influences recognition accuracy or 
user experience.

Third, cultural and linguistic generalizability should be explored. Tuna et al.~\cite{tuna2024culture} have shown that LLMs exhibit varying degrees of 
cultural alignment across languages, with LLMs often reflecting predominantly 
English-speaking cultural norms. The linguistic expression of vulnerability, 
control, urgency, or compassion may vary across cultures, and patterns of \textit{perceived role fidelity} observed in our German-language study may not generalize to other 
linguistic or cultural contexts. Replicating this evaluation across diverse 
languages and cultural populations would reveal whether \textit{role fidelity} is 
perceived similarly across contexts or whether culturally specific adaptation of role definitions is necessary.

Fourth, future work could extend inner-part simulation beyond text by incorporating multimodal representations, such as AI-generated imagery, to support the externalization and exploration of internal experiences. Early exploratory work outside the peer-reviewed literature has begun to investigate such approaches, for example by using generative models to create visual representations of inner parts that users can reflect on and interpret \cite{aiart2025}. While such approaches remain exploratory, they point toward broader possibilities for multimodal inner-part simulation.

Another direction is to explore multi-agent approaches in which simulated inner parts interact or ``debate'' with each other, inspired by recent work on multi-agent LLM systems that improve reasoning through structured interaction~\cite{du2023debate}.

Finally, our work examined three IFS part categories---\textit{Manager}, \textit{Firefighter}, and \textit{Exile}---alongside the \textit{Self}, operationalized here as four target roles. Individuals may experience many specific parts within the three part categories (e.g., ``Inner Critic'', ``Perfectionist''). Future research could investigate whether LLMs can simulate such fine-grained part distinctions or whether category-level simulation represents a practical boundary for current LLMs.

\bibliographystyle{IEEEtran}
\bibliography{references.bib}

@book{schwartz2021,
  author    = {Schwartz, Richard C.},
  title     = {{No Bad Parts: Healing Trauma and Restoring Wholeness with the Internal Family Systems Model}},
  year      = {2021},
  publisher = {Sounds True},
  address   = {Boulder, CO},
  isbn      = {9781683646686}
}

@book{schwartz2023,
  author    = {Schwartz, Richard C.},
  title     = {{Introduction to Internal Family Systems}},
  year      = {2023},
  publisher = {Sounds True},
  address   = {Boulder, CO},
  isbn      = {9781683643616}
}

@misc{barr2023,
  author       = {Barr, Nick},
  title        = {{Enhancing Self-Therapy with Internal Family Systems and AI}},
  year         = {2023},
  month        = oct,
  howpublished = {\url{https://allbein.gs/ifs}},
  note         = {Essay / Online Article, Accessed 2026-03-08}
}

@inproceedings{mind2025,
  author    = {Chen, Yujia and Li, Changsong and Wang, Yiming and Ju, Tianjie and Xiao, Qingqing and Zhang, Nan and Kong, Zifan and Wang, Peng and Yan, Binyu},
  title     = {{MIND: Towards Immersive Psychological Healing with Multi-Agent Inner Dialogue}},
  booktitle = {EMNLP 2025},
  editor    = {Christodoulopoulos, Christos and Chakraborty, Tanmoy and Rose, Carolyn and Peng, Violet},
  year      = {2025},
  month     = nov,
  address   = {Suzhou, China},
  publisher = {ACL},
  doi       = {10.18653/v1/2025.findings-emnlp.499},
  url       = {https://aclanthology.org/2025.findings-emnlp.499},
  isbn      = {979-8-89176-335-7}
}

@article{haber2025,
  author  = {Haber, Yuval and Hadar Shoval, Dorit and Levkovich, Inbar and Yinon, Dror and Gigi, Karny and Pen, Oori and Angert, Tal and Elyoseph, Zohar},
  title   = {{The Externalization of Internal Experiences in Psychotherapy Through Generative Artificial Intelligence: A Theoretical, Clinical, and Ethical Analysis}},
  journal = {Frontiers in Digital Health},
  year    = {2025},
  volume  = {7},
  pages   = {1512273},
  doi     = {10.3389/fdgth.2025.1512273},
  url     = {https://doi.org/10.3389/fdgth.2025.1512273}
}

@article{harrer2024,
  author  = {Harrer, Michael E. and Oswald, Wolfgang and Pollani, Eva},
  title   = {{Arbeit Mit Pers{\"o}nlichkeitsanteilen in Der Psychodynamischen Psychotherapie}},
  journal = {Psychotherapie Forum},
  year    = {2024},
  volume  = {28},
  number  = {3--4},
  pages   = {91--97},
  doi     = {10.1007/s00729-024-00258-y},
  url     = {https://doi.org/10.1007/s00729-024-00258-y}
}

@article{spearman1904proof,
  title={{The Proof and Measurement of Association between two Things}},
  author={Spearman, Charles},
  journal={The American Journal of Psychology},
  volume={15},
  number={1},
  pages={72--101},
  year={1904},
  publisher={JSTOR},
  doi= {10.2307/1412159},
  url= {https://doi.org/10.2307/1412159},
}

@book{mose2026,
  author    = {Mose, Melissa},
  title     = {{Internal Family Systems Therapy for OCD: A Clinician's Guide}},
  year      = {2025},
  publisher = {Routledge},
  doi       = {10.4324/9781003449812},
  url       = {https://doi.org/10.4324/9781003449812}
}

@book{redfern2023,
  editor    = {Redfern, Emma E.},
  title     = {{Internal Family Systems Therapy: Supervision and Consultation}},
  year      = {2022},
  publisher = {Routledge},
  address   = {New York, NY, USA},
  doi       = {10.4324/9781003044864},
  url       = {https://doi.org/10.4324/9781003044864}
}

@inproceedings{park2023,
  author    = {Park, Joon Sung and O'Brien, Joseph C. and Cai, Carrie J. and Morris, Meredith Ringel and Liang, Percy and Bernstein, Michael S.},
  title     = {{Generative Agents: Interactive Simulacra of Human Behavior}},
  booktitle = {UIST},
  year      = {2023},
  address   = {San Francisco, CA, USA},
  publisher = {ACM},
  doi       = {10.1145/3586183.3606763},
  url       = {https://doi.org/10.1145/3586183.3606763}
}

@article{szedel2023,
  author  = {Szedel, Jacek and Wieczorek, Bo{\.z}ena},
  title   = {{Estimating Ego States: The Machine Learning Perspective}},
  journal = {Edukacyjna Analiza Transakcyjna},
  year    = {2023},
  volume  = {12},
  pages   = {103--119},
  doi     = {10.16926/eat.2023.12.06},
  url     = {https://doi.org/10.16926/eat.2023.12.06}
}

@inproceedings{patientpsi2025,
  author    = {Wang, Ruiyi and Milani, Stephanie and Chiu, Jamie C. and Zhi, Jiayin and Eack, Shaun M. and Labrum, Travis and Murphy, Samuel M. and Jones, Nev and Hardy, Kate V. and Shen, Hong and Fang, Fei and Chen, Zhiyu},
  title     = {{PATIENT-$\Psi$: Using Large Language Models to Simulate Patients for Training Mental Health Professionals}},
  booktitle = {EMNLP},
  year      = {2024},
  address   = {Miami, Florida, USA},
  publisher = {ACL},
  doi       = {10.18653/v1/2024.emnlp-main.711},
  url       = {https://aclanthology.org/2024.emnlp-main.711/}
}

@misc{aiart2025,
  author = {Grace, Skye},
  title = {{Expanding Internal Family Systems Through AI: Limitless Possibilities for Integration}},
  year = {2025},
  howpublished = {\url{https://partsandself.org/expanding-internal-family-systems-through-ai-limitless-possibilities-for-integration}},
  note = {Accessed: 2026-06-22}
}

@misc{insideout2015,
  title        = {{Inside Out}},
  year         = {2015},
  howpublished = {Motion picture},
  director     = {Pete Docter and Ronnie del Carmen},
  producer     = {Jonas Rivera},
  organization = {Pixar Animation Studios},
  note         = {Distributed by Walt Disney Pictures}
}

@article{mantena2025,
  author = {Mantena, S. and Johnson, A. and Oppezzo, M. and others},
  title = {{Fine-tuning LLMs in Behavioral Psychology for Scalable Health Coaching}},
  journal = {npj Cardiovascular Health},
  volume = {2},
  pages = {48},
  year = {2025},
  doi = {10.1038/s44325-025-00083-5}
}

@article{du2023debate,
  title = {{Improving Factuality and Reasoning in Language Models through Multiagent Debate}},
  author = {Du, Yilun and Li, Shuang and Torralba, Antonio and Tenenbaum, Joshua B. and Mordatch, Igor},
  booktitle    = {Proc. 41st Int. Conf. Mach. Learn. ({ICML})},
  series       = {Proceedings of Machine Learning Research},
  volume       = {235},
  pages        = {11733--11763},
  year         = {2024},
  month        = jul,
  publisher    = {PMLR},
  url          = {https://proceedings.mlr.press/v235/du24e.html},
}

@incollection{dempsey2025,
  author    = {Dempsey, Shaun},
  title     = {{Internal Family Systems (IFS): History, Concepts, Training, and Future}},
  booktitle = {The Palgrave Handbook of Third-Wave Psychotherapies},
  publisher = {Palgrave Macmillan},
  address   = {Cham, Switzerland},
  year      = {2025},
  pages     = {781--800},
  doi       = {10.1007/978-3-032-00353-9_32},
  url       = {https://doi.org/10.1007/978-3-032-00353-9_32}
}

@inproceedings{schaaff2023empathy,
  author    = {Kristina Schaaff and Caroline Reinig and Tim Schlippe},
  title     = {{Exploring ChatGPT's Empathic Abilities}},
  booktitle = {{ACII}},
  year      = {2023},
  address   = {Cambridge, MA, USA},
  month     = {September},
  doi       = {10.1109/ACII59096.2023.10388208},
}

@inproceedings{kuehbacher2024teacher,
  author    = {Timo Kühbacher and Tim Schlippe and Kristina Schaaff},
  title     = {{Which Chatbot Is the Most Empathic Teacher?}},
  booktitle = {{AIET}},
  year      = {2024},
  address   = {Barcelona, Spain},
  month     = {July},
  doi       = {10.1007/978-981-97-9255-9_5},
}

@inproceedings{tuna2024culture,
  author    = {Mustafa Tuna and Kristina Schaaff and Tim Schlippe},
  title     = {{Effects of Language- and Culture-Specific Prompting on ChatGPT}},
  booktitle = {{FLLM}},
  year      = {2024},
  address   = {Dubai, UAE},
  doi       = {10.1109/FLLM63129.2024.10852463},
}

@inproceedings{pimenta2025consciousness,
  author    = {Rui A. Pimenta and Tim Schlippe and Kristina Schaaff},
  title     = {{Assessing Consciousness-Related Behaviors in Large Language Models Using the Maze Test}},
  booktitle = {{ACII}},
  year      = {2025},
  address   = {Canberra, Australia},
  url       = {https://arxiv.org/pdf/2508.16705}
}

@article{psychadapter2025,
  author = {Vu, H. and Nguyen, H. A. and Ganesan, A. V. and others},
  title = {{PsychAdapter: Adapting LLMs to Reflect Traits, Personality, and Mental Health}},
  journal = {npj Artificial Intelligence},
  volume = {2},
  pages = {26},
  year = {2026},
  doi = {10.1038/s44387-026-00071-9}
}

@inproceedings{jeon2025future,
  author = {Jeon, Hayeon and Yoon, Suhwoo and Lee, Keyeun and Kim, Seo Hyeong and Kim, Esther Hehsun and Cho, Seonghye and Ko, Yena and Yang, Soeun and Dabbish, Laura and Zimmerman, John and Kim, Eun-mee and Lim, Hajin},
  title = {{Letters from Future Self: Augmenting the Letter-Exchange Exercise with LLM-based Agents to Enhance Young Adults' Career Exploration}},
  booktitle = {CHI},
  year = {2025},
  publisher = {ACM},
  doi = {10.1145/3706598.3714206}
}

@inproceedings{jeon2026innerpond,
  author = {Jeon, Hayeon and Ahn, Dakyeom and Pang, Sunyu and Choi, Yunseo and Yoon, Suhwoo and Lee, Joonhwan and Kim, Eun-mee and Lim, Hajin},
  title = {{InnerPond: Fostering Inter-Self Dialogue with a Multi-Agent Approach for Introspection}},
  booktitle = {CHI},
  year = {2026},
  publisher = {ACM},
  doi = {10.1145/3772318.3791248}
}

@article{hermans1996,
  author = {Hermans, Hubert J. M.},
  title = {{Voicing the Self: From Information Processing to Dialogical Interchange}},
  journal = {Psychological Bulletin},
  volume = {119},
  number = {1},
  pages = {31--50},
  year = {1996},
  doi = {10.1037/0033-2909.119.1.31},
}

@inproceedings{Pimenta2026EvaluatingMultimodalqf5z,
  author = {Rui A. Pimenta and Tim Schlippe and Baskhad Idrisov and Kristina Schaaff},
  title = {{Evaluating Multimodal Maze Navigation in LLMs: Perceptual Grounding and Perspective Consistency}},
  booktitle = {FLLM},
  address   = {Barcelona, Spain},
  year = {2026}
}

@inproceedings{Ryser2027DoLLMp8dx,
  author = {Adrian Ryser and Tim Schlippe},
  title = {{Do LLM-Generated Inner-Part Utterances Fit? Agreement and Ambiguity in Human Judgments}},
  booktitle = {HICSS 2027},
  address   = {Waikoloa Village, Hawaii, USA},
  year = {2027}
}

\end{document}